\pdfoutput=1
\documentclass{article}
\usepackage[T1]{fontenc}
\usepackage{preprint,times}

\usepackage{amsmath,amsfonts,bm}

\def\eqref#1{equation~\ref{#1}}
\def\1{\bm{1}}

\DeclareMathAlphabet{\mathsfit}{\encodingdefault}{\sfdefault}{m}{sl}
\SetMathAlphabet{\mathsfit}{bold}{\encodingdefault}{\sfdefault}{bx}{n}

\usepackage{float}
\usepackage[
  pdftitle={Bicameral: Memory-Efficient Transformer via Latent Tensor Rematerialization},
  pdfauthor={Zhongyi Kurt Gu, Vikram Iyer, Mark Oskin}
]{hyperref}
\usepackage{url}
\usepackage{graphicx}
\usepackage{booktabs}
\usepackage{multirow}
\usepackage{amsmath,amssymb}
\usepackage{xcolor}
\usepackage{microtype}
\usepackage[capitalize,noabbrev]{cleveref}

\title{Bicameral: Memory-Efficient Transformer \\ via Latent Tensor Rematerialization}

\author{Zhongyi Kurt Gu, Vikram Iyer \& Mark Oskin \\
Paul G. Allen School of Computer Science \& Engineering\\
University of Washington\\
Seattle, WA 98195, USA \\
\texttt{\{kgu10,vsiyer,oskin\}@cs.washington.edu}
}

\begin{document}

\maketitle

\begin{abstract}
Memory capacity limits the size of language models that can be trained and served on given hardware.
Quantization lowers the precision of each weight, but leaves the number of trainable parameters unchanged, and with it the gradients and optimizer states that dominate training memory.
We introduce \textbf{Latent Tensor Rematerialization} (LTR), which generates each weight matrix on demand from compressed latent codes using small learned generators, converting standard weight matrices into recomputable activations.
LTR reduces memory by directly storing fewer parameters and optimizer states rather than lowering precision, trading underutilized compute for memory while remaining compatible with quantization.
We validate LTR with \textbf{Bicameral}, a LLaMA-style transformer architecture whose projection matrices are generated by small per-matrix generators.
We train Bicameral models with 2B effective parameters on 10B and 40B tokens, and find that Bicameral matches the uncompressed baseline on perplexity and zero-shot benchmarks at both horizons while reducing stored parameters by 50\% and training memory usage by up to 48\%.
\end{abstract}

\section{Introduction}
\label{sec:intro}

Language-model quality improves predictably with parameter count~\citep{kaplan2020scaling,hoffmann2022training}, and memory capacity is one of the main limits on how many parameters can be trained and served on given hardware.
In training, the weights themselves are the smaller part of this memory.
With AdamW and mixed precision, every trainable parameter carries an FP32 master copy, gradient and two optimizer moments, 16 bytes in total, compared with 2 bytes for the BF16 weight used in the forward pass~\citep{micikevicius2018mixed,rajbhandari2020zero}; a 2B-parameter model therefore needs 33\,GB of memory to train, excluding activations.

Quantization and quantization-aware training lower forward-pass weight precision~\citep{frantar2022gptq,lin2024awq,liu2024llmqat,fp8}, but leave the number of trainable parameters unchanged and typically keep optimizer states in full precision. Consequently, quantization shrinks \textit{inference} memory while leaving the training memory footprint large.

Meanwhile, compute is often underutilized. Decoding at small batch sizes performs about one FLOP per byte of weights read, whereas an H200 needs about 200 FLOPs/byte to be compute-bound~\citep{nvidia2024h200,williams2009roofline,pope2023efficiently}, and even well-optimized training runs reach only 38--55\% model FLOP utilization (MFU)~\citep{chowdhery2023palm,grattafiori2024llama3,jiang2024megascale}. 

Combining these observations on memory and compute, we use spare compute to \textbf{generate} full-size weight matrices from fewer stored parameters, performing on-the-fly model decompression. This reduces both persistent inference memory and training memory, because only the stored parameters maintain gradients and optimizer states. 

\begin{figure}[t]
\centering
\includegraphics[width=0.95\linewidth]{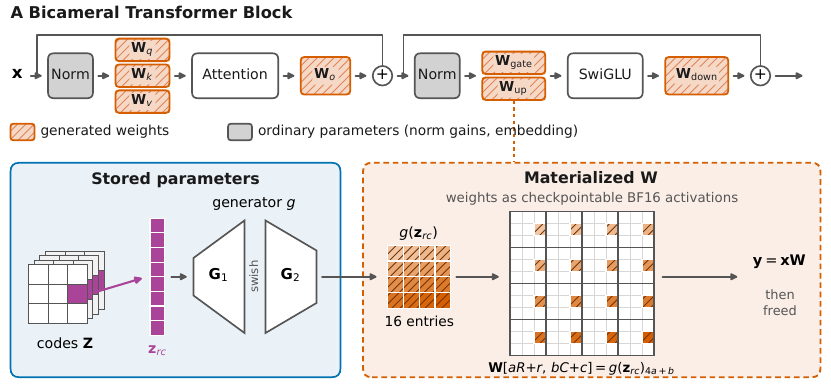}
\caption{\textbf{Top}: all seven projections of every block are generated from latent codes. At $2\times$ and $4\times$ compression each stored code value generates two or four matrix weights, respectively. 
\textbf{Bottom}: rematerialization of one matrix. Only the stored parameters are trainable and maintain optimizer states; each code $\mathbf{z}_{rc}$, one $Q$-vector of $\mathbf{Z}$, is decoded into 16 entries placed at $(r,c)$ of each of the 16 large tiles of $\mathbf{W}$, which exists in BF16 and is freed after use.}
\label{fig:arch}
\end{figure}

We name this technique \emph{Latent Tensor Rematerialization} (LTR): each weight matrix is produced on demand by a small learned generator from compressed latent codes, and treated as an activation rather than a parameter. It is computed when needed, discarded, and recomputed for the backward pass, similar to activation checkpointing~\citep{chen2016training}.
Because only the latent codes and generators are trainable parameters, LTR shrinks master weights, gradients, and both optimizer moments together while storing the model in compressed form. Because LTR reduces parameter count rather than numerical precision, LTR composes directly with quantization for further memory savings.
We validate LTR with \textbf{Bicameral}, a LLaMA-style transformer architecture in which every projection matrix is generated by a tiny private generator through a \emph{global} tiling (\cref{fig:arch}).

We make the following contributions:
\begin{itemize}
  \item \textbf{Latent Tensor Rematerialization}, which turns weight matrices into recomputable activations so memory scales with compact latent codes rather than rematerialized model size in both training and inference (\cref{sec:method}).
  \item \textbf{Bicameral}, which realizes LTR with tiny per-matrix generators and global tiling. Across 10B- and 40B-token pre-training ($\approx$5 and $\approx$20 tokens per effective parameter), Bicameral matches a standard 2B baseline in perplexity and zero-shot accuracy with \textbf{50\%} fewer stored parameters, and outperforms standard transformers at equal stored size (\cref{sec:method:bicameral,sec:experiments}).
  \item \textbf{Optimized kernels and distributed support} that generate and consume weights on the fly, cutting resident weight and checkpointed training memory by up to 70\%, speeding up memory-bound decoding by up to 1.40$\times$ ($2\times$) and 1.79$\times$ ($4\times$) on an RTX PRO 6000 Blackwell GPU, sustaining 52.9--54.1\% MFU, and extending to FSDP and 3D/4D parallelism (\cref{sec:exp:memory,app:kernels,app:distributed}).
\end{itemize}

\section{Related Work}
\label{sec:related}

\paragraph{Quantization and distillation.}
After training, weights can be quantized to 8 bits~\citep{dettmers2022llmint8,xiao2023smoothquant}, 4 bits~\citep{frantar2022gptq,lin2024awq} or fewer~\citep{egiazarian2024aqlm,tseng2024quip}, and quantization-aware or low-precision training uses FP8, FP4 or ternary weights in the forward pass~\citep{liu2024llmqat,bondarenko2024lrqat,micikevicius2022fp8,fp8,rouhani2023microscaling,nvfp4,wang2023bitnet,ma2024era}.
These low-precision methods keep the full number of trainable parameters, each with a master copy, gradient, and two optimizer moments~\citep{micikevicius2018mixed,rajbhandari2020zero}. Optimizer-state compressors~\citep{dettmers2022optim8bit,shazeer2018adafactor,zhang2024adammini,zhao2024galore,zhu2025apollo,zmushko2024frugal} shrink optimizer states during training, but retain the full parameter count, gradients, and inference weights. Bicameral shrinks stored parameters, gradients, optimizer states, and inference weights together, and remains compatible with both quantization and memory-efficient optimizers.
Distillation~\citep{hinton2015distilling,sanh2019distilbert,gu2024minillm} and pruning~\citep{frantar2023sparsegpt,sun2024wanda,xia2024sheared,muralidharan2024compact} derive a smaller model from a trained larger one, whereas Bicameral is trained from scratch at its final stored size without requiring a teacher model.

\paragraph{Low-rank and structured matrices.}
Low-rank methods reduce a model's memory footprint in fine-tuning~\citep{hu2022lora,liu2024dora} and pre-training~\citep{zhao2024galore,lialin2024relora,kamalakara2022exploring}.
More generally, structured matrices represent a large weight matrix with fewer parameters, as products of small block-diagonal or tensor factors~\citep{novikov2015tensorizing,dao2022monarch,qiu2024compute} or through a fixed hash into a shared pool~\citep{chen2015hashednets}, and cross-layer sharing~\citep{lan2019albert,dehghani2018universal,bae2025relaxed} likewise executes a larger computation than it stores.
Structured factorizations such as Monarch~\citep{dao2022monarch} reduce FLOPs via block-diagonal products (switching to dense weights for the final 10\% of GPT-2 pre-training), whereas Bicameral preserves dense computation via learned nonlinear generators. We compare against low-precision, GaLore, APOLLO, low-rank, and end-to-end Monarch baselines in \cref{sec:exp:quant}.

\paragraph{Hypernetworks and weight compression.}
Hypernetworks generate one model's weights using another~\citep{ha2017hypernetworks,platanios2018contextual,brock2018smash,knyazev2021ghn}, including in chunks from learned embeddings~\citep{vonoswald2020continual}.
Static hypernetworks train convolutional networks from scratch with fewer stored parameters than generated kernels, at some accuracy cost~\citep{ha2017hypernetworks}.
For transformers, hypernetworks generate task-specific adapters atop ordinary weights~\citep{karimi2021hyperformer,charakorn2025t2l}, and learned decoders or latent-space weight representations compress already-trained LLMs for inference~\citep{nwc2025,tian2025pocketllm,lee2025littlebit,fan2026hypercompression}.
Bicameral instead generates every projection from compressed codes during pre-training from scratch, reducing both training and inference memory.

\paragraph{Rematerialization.}
Activation checkpointing recomputes discarded activations in the backward pass~\citep{chen2016training,jain2020checkmate,kirisame2021dynamic,korthikanti2023reducing}; LTR extends this technique to weight matrices by generating them from compressed latent representations.

\section{Method}
\label{sec:method}

\subsection{Latent Tensor Rematerialization}
\label{sec:method:ltr}

For a projection $\mathbf{y}=\mathbf{x}\mathbf{W}$ with $\mathbf{W}\in\mathbb{R}^{d_{\mathrm{in}}\times d_{\mathrm{out}}}$, LTR computes the weights from a smaller set of stored parameters,
\begin{equation}
  \mathbf{W} = \mathcal{A}\big(g_{\phi}(\mathbf{Z})\big),
  \label{eq:ltr}
\end{equation}
where $\mathbf{Z}$ are learned latent codes, $g_{\phi}$ is a small learned generator applied to each code, and $\mathcal{A}$ is a fixed map that places the generated values in the matrix.
Only $\mathbf{Z}$ and $\phi$ are parameters; $\mathbf{W}$ is an activation of the generator.
The backward pass forms $\partial\mathcal{L}/\partial\mathbf{W}=\mathbf{x}^{\top}\partial\mathcal{L}/\partial\mathbf{y}$ as usual and applies the generator's vector--Jacobian product; when $\mathbf{W}$ is needed again it is regenerated.
The 16 bytes of mixed-precision optimizer state are thus paid per stored parameter, $|\mathbf{Z}|+|\phi|$, rather than per matrix entry, and at inference the model is stored as codes and generators, each at any precision.

LTR trades additional computation for lower memory: a generator with hidden width $H$ that emits $t^2$ values per $Q$-dimensional code costs $H(1+1/\rho)$ multiply-adds per generated entry, where $\rho=t^2/Q$ is the compression ratio, independent of the number of tokens that use $\mathbf{W}$. This cost amortizes over the batch in training, and at inference is absorbed by compute that memory-bound decoding leaves idle (\cref{sec:limitations}).

\subsection{The Bicameral Transformer Architecture}
\label{sec:method:bicameral}

Bicameral is a pre-norm LLaMA-style transformer~\citep{touvron2023llama} with RMSNorm~\citep{zhang2019root}, rotary embeddings~\citep{su2023roformer}, grouped-query attention~\citep{ainslie2023gqa}, SwiGLU~\citep{shazeer2020glu} and a tied embedding.
All seven projections of every block ($\mathbf{W}_{q,k,v,o}$, $\mathbf{W}_{\mathrm{gate},\mathrm{up},\mathrm{down}}$) are generated; the embedding and normalization gains are ordinary parameters and left uncompressed.
A Bicameral model executes exactly the computation of the corresponding standard transformer, in which every projection is an ordinary trainable matrix; we call the parameter count of that standard model Bicameral's \emph{effective} size.

\paragraph{Codes and generators.}
Each projection has its own code grid $\mathbf{Z}\in\mathbb{R}^{R\times C\times Q}$, $R=d_{\mathrm{in}}/t$, $C=d_{\mathrm{out}}/t$, and its own generator
\begin{equation}
  g(\mathbf{z}) = \mathbf{G}_2\,\operatorname{swish}_{\beta}(\mathbf{G}_1\mathbf{z}),\qquad
  \operatorname{swish}_{\beta}(u)=u\,\sigma(\beta u),
  \label{eq:generator}
\end{equation}
with $\mathbf{G}_1\in\mathbb{R}^{H\times Q}$, $\mathbf{G}_2\in\mathbb{R}^{t^2\times H}$ and a learned scalar $\beta$.
We use $t=4$, $H=256$, and $Q=8$ ($2\times$ compressed) or $Q=4$ ($4\times$ compressed).
A generator therefore has $256Q+4097$ parameters; with one generator per matrix and $7$ Bicameral matrices per layer, the 140 generators of our 20-layer $2\times$ model take up about 0.087\% of its stored parameters.

\paragraph{Global tiling.}
While prior model compression methods usually group weights into local tiles or vectors~\citep{frantar2022gptq,lin2024awq,egiazarian2024aqlm,tseng2024quip}, Bicameral achieves lower perplexity by distributing each code's outputs globally across the matrix.
The matrix $\mathbf{W}$ is divided into a $t\times t$ grid of large tiles of size $R\times C$, and code $\mathbf{z}_{rc}$ supplies entry $(r,c)$ of every large tile:
\begin{equation}
  \mathbf{W}[aR+r,\;bC+c] = g(\mathbf{z}_{rc})_{ta+b},\qquad a,b\in\{0,\dots,t-1\}.
  \label{eq:global}
\end{equation}
Each large tile is generated from all $RC$ codes through one generator output (\cref{fig:arch}).
\emph{Local} tiling instead places a code's $t^2$ values in a contiguous $t\times t$ block.
We ablate this design choice in \cref{sec:ablation:tiling}.

\section{Experiments}
\label{sec:experiments}

\begin{table}[t]
\centering
\caption{Pre-training and zero-shot evaluation at 10B and 40B tokens. Stored counts exclude the tied embedding; all Bicameral rows materialize 1{,}982M projection weights. Validation perplexity (PPL) is measured on 39{,}072 held-out sequences; zero-shot accuracy (\%) is length-normalized for ARC, HellaSwag, and PIQA and plain accuracy for WinoGrande and LAMBADA.}
\label{tab:main}
\small
\renewcommand{\arraystretch}{0.95}
\setlength{\tabcolsep}{3.4pt}
\begin{tabular}{lrcccccccc}
\toprule
Model & Stored & PPL & ARC-e & ARC-c & HellaS. & PIQA & WinoG. & LAMB. & Avg. \\
\midrule
\multicolumn{10}{l}{\emph{10B tokens (576 sequences/update, $\approx$5 tokens per effective parameter)}} \\
STD 2B & 1{,}982M & \textbf{14.52} & 48.9 & 25.1 & 50.2 & \textbf{72.4} & \textbf{54.1} & 49.6 & 50.0 \\
Bicameral $2\times$ & 992M & 14.56 & \textbf{50.3} & 26.1 & \textbf{50.9} & 71.8 & 53.7 & \textbf{50.2} & \textbf{50.5} \\
Bicameral $4\times$ & 496M & 15.72 & 46.5 & \textbf{26.6} & 46.4 & 70.5 & 49.7 & 46.5 & 47.7 \\
STD 1B & 973M & 15.91 & 45.5 & 25.9 & 45.2 & 69.8 & 51.9 & 46.0 & 47.4 \\
\midrule
\multicolumn{10}{l}{\emph{40B tokens (2{,}304 sequences/update, $\approx$20 tokens per effective parameter)}} \\
STD 2B & 1{,}982M & 12.68 & 52.9 & \textbf{28.9} & 58.0 & 73.1 & 56.6 & 55.7 & 54.2 \\
Bicameral $2\times$ & 992M & \textbf{12.49} & \textbf{56.3} & 28.2 & \textbf{60.0} & \textbf{74.5} & \textbf{58.0} & \textbf{58.4} & \textbf{55.9} \\
STD 1B & 973M & 14.13 & 48.4 & 26.5 & 51.3 & 71.2 & 53.1 & 49.8 & 50.0 \\
\bottomrule
\end{tabular}
\end{table}

\begin{figure}[t]
\centering
\includegraphics[width=0.98\linewidth]{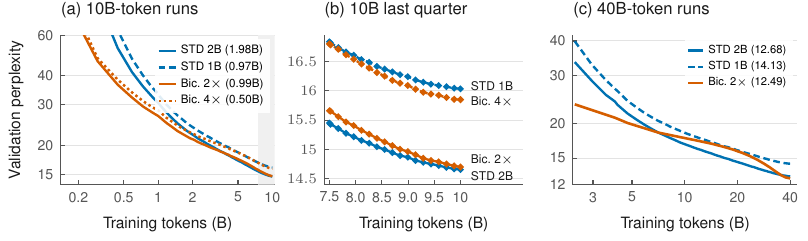}
\caption{Validation perplexity (640-sequence held-out subset). (a) Full 10B runs (parentheses: stored projection parameters). (b) Last quarter of 10B training. (c) Full 40B runs (parentheses: final 39{,}072-sequence PPL).}
\label{fig:loss}
\end{figure}

Our experiments test whether materialized weights match an equal-effective-size dense model at half the stored parameters and outperform an equal-stored-size dense model at equal tokens.
We test both in 10B- and 40B-token pre-training (\cref{sec:exp:main}), evaluate downstream tasks, quantization, and matched-budget baselines (\cref{sec:exp:quant}), and profile memory, throughput, MFU, and distributed scaling (\cref{sec:exp:memory}).

\subsection{Setup}
\label{sec:exp:setup}

We call a transformer whose projections are ordinary trainable matrices a \emph{standard} transformer (STD).
Our main model is a 20-layer STD with $d_{\mathrm{model}}=3072$, grouped-query attention with 24 query and 6 key--value heads, and a SwiGLU width of 8192; this architecture has 1.98B projection parameters and 2.08B parameters in total (\textbf{STD 2B}).
Bicameral $2\times$ and $4\times$ execute the exact same dense computation with $Q=8$ and $Q=4$ codes.
Because weight generation adds only 0.27\% ($2\times$) and 0.21\% ($4\times$) to training FLOPs in the 10B-token runs and 0.13\% in the 40B-token run (\cref{app:kernels}), comparisons between Bicameral and STD 2B at equal tokens are approximately iso-FLOP.
To match Bicameral $2\times$'s stored size with a standard transformer, we train a 16-layer, width-2048 model (\textbf{STD 1B}, 973M vs.\ 992M non-embedding parameters).

All four 10B-token runs see the same 10.0B FineWeb tokens~\citep{fineweb} in the same order over 33{,}909 updates of 576 sequences (295k tokens/update).
The 40B-token runs keep the 33{,}909-update schedule and increase the batch size to 2{,}304 sequences per update (1.18M tokens/update across 4 H200s), reaching about 20 tokens per effective parameter~\citep{hoffmann2022training}.
STD models use standard AdamW settings from LLaMA, Llama 2, and Pythia~\citep{touvron2023llama,touvron2023llama2,biderman2023pythia}; consistent with prior structured-matrix architectures~\citep{qiu2024compute}, Bicameral uses component-specific learning rates, initialization, and the code decay of \cref{sec:ablation:decay} selected on small proxy models (\cref{app:hparams}).
We report validation perplexity on 39{,}072 held-out sequences of 512 tokens; each 2B configuration is trained once, and seed and evaluation noise are small next to the reported differences (\cref{app:noise}).

\subsection{Materialized weights versus standard weights}
\label{sec:exp:main}

\paragraph{Equal effective size (10B tokens).}
Bicameral $2\times$ reaches a validation perplexity of 14.56 against 14.52 for STD 2B while storing half the projection parameters (\cref{tab:main}, \cref{fig:loss}a,b). Halving STD 2B by training a smaller standard architecture instead (STD 1B) raises perplexity to 15.91.

\paragraph{Equal stored size (10B tokens).}
At the same stored size and token budget, Bicameral $2\times$ achieves 8.5\% lower perplexity than STD 1B (14.56 vs.\ 15.91), maintaining a steady lead through the second half of training.
Bicameral $4\times$, with 51\% of STD 1B's stored parameters, also reaches lower perplexity (15.72 vs.\ 15.91). Generating weights from latent codes therefore outperforms training a smaller dense network at the same stored parameter budget.

\paragraph{Longer training (40B tokens).}
At 40B tokens ($\approx$20 tokens per effective parameter; \cref{tab:main}, \cref{fig:loss}c), Bicameral $2\times$ reaches a validation perplexity of 12.49 against 12.68 for STD 2B and 14.13 for STD 1B, maintaining an 11.6\% perplexity advantage over STD 1B at equal stored size.

\subsection{Downstream performance, quantization, and matched-budget baselines}
\label{sec:exp:quant}

\paragraph{Zero-shot accuracy.}
On ARC~\citep{clark2018arc}, HellaSwag~\citep{zellers2019hellaswag}, PIQA~\citep{bisk2020piqa}, WinoGrande~\citep{sakaguchi2020winogrande}, and LAMBADA~\citep{paperno2016lambada}, evaluated zero-shot via the LM Evaluation Harness~\citep{eval-harness}, downstream accuracy tracks validation perplexity at both horizons (\cref{tab:main}).
At 10B tokens, Bicameral $2\times$ and STD 2B match on average (50.5 vs.\ 50.0), while Bicameral $2\times$ outperforms STD 1B on all six tasks (+3.1 points on average) and Bicameral $4\times$ matches STD 1B with half the stored parameters (47.7 vs.\ 47.4).
At 40B tokens, Bicameral $2\times$ reaches a six-task average of 55.9 against 54.2 for STD 2B and 50.0 for STD 1B, improving over STD 2B on five of the six tasks.

\begin{figure}[t]
\centering
\includegraphics[width=0.93\linewidth]{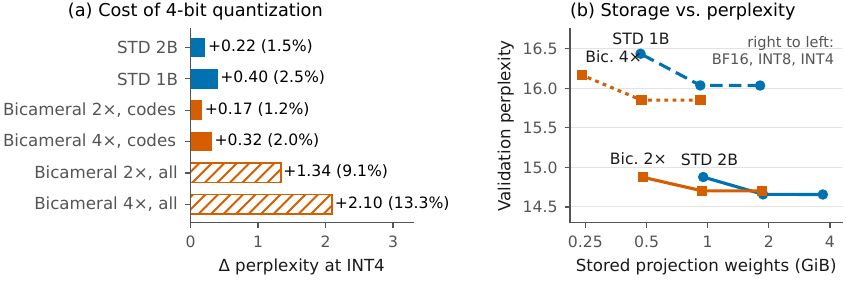}
\caption{Round-to-nearest weight quantization (groups of 128) of the 10B models (640-sequence subset). (a) INT4 perplexity increase; Bicameral quantizes codes with FP32 generators, or both (hatched). INT8 costs $\le 0.005$. (b) Perplexity against projection weight storage.}
\label{fig:quant}
\end{figure}

\paragraph{Quantization sensitivity.}
We apply weight-only round-to-nearest quantization to STD projections and to Bicameral's stored codes (\cref{fig:quant}; full results in \cref{app:quant}). INT8 is near-lossless across all models.
At INT4, Bicameral's latent codes are no more sensitive to quantization than ordinary weights: perplexity rises by 1.2\% ($2\times$) and 2.0\% ($4\times$), versus 1.5\% and 2.5\% for STD 2B and STD 1B.
Quantizing the tiny generators as well raises the cost to 9--13\% because each generator's error propagates to every entry of its matrix, whereas keeping generators in FP32 adds only 0.01 bits per materialized weight.
LTR and quantization therefore compose multiplicatively (\cref{fig:quant}b): INT4-code Bicameral $2\times$ matches INT4 STD 2B at half its storage (2.1 vs.\ 4.1 bits per materialized weight), and INT4-code Bicameral $4\times$ at 1.0 bit per weight outperforms INT4 STD 1B at half its storage.

\begin{table}[t]
\centering
\caption{Matched-budget pre-training comparison (20 layers, width 3072, 1B tokens, 3{,}392 updates). Training state includes FP32 weights, gradients, and optimizer moments (with embedding). GaLore, APOLLO, and Monarch use published method settings with learning-rate sweeps (\cref{app:hparams}); Monarch trains compressed end-to-end with Bicameral's $2\times$ embedding/norm LR.}
\label{tab:baselines}
\footnotesize
\renewcommand{\arraystretch}{0.94}
\setlength{\tabcolsep}{4.8pt}
\begin{tabular}{llrrr}
\toprule
Category & Method & Stored & Training state & Val.\ PPL \\
\midrule
Dense baseline & STD 2B, BF16 / AdamW & 1{,}982M & 33.3\,GB & 24.00 \\
\multirow{2}{*}{Low-precision training} & STD 2B, FP8 training & 1{,}982M & 33.3\,GB & 24.02 \\
 & STD 2B, MXFP4 training & 1{,}982M & 33.3\,GB & 24.27 \\
\multirow{2}{*}{Optimizer-state compression} & STD 2B + GaLore (rank $d/2$) & 1{,}982M & 27.3\,GB & 24.12 \\
 & STD 2B + APOLLO (rank 256) & 1{,}982M & 19.3\,GB & 36.86 \\
\midrule
\multirow{4}{*}{$2\times$ parameter compression} & Low-rank $2\times$ & 992M & 17.4\,GB & 26.11 \\
 & Monarch $2\times$ & 992M & 17.4\,GB & 25.54 \\
 & Bicameral $2\times$ ($1\times$ emb./norm LR) & 992M & 17.4\,GB & 23.15 \\
 & Bicameral $2\times$ ($2\times$ emb./norm LR) & 992M & 17.4\,GB & \textbf{22.34} \\
\multirow{3}{*}{$4\times$ parameter compression} & Low-rank $4\times$ & 496M & 9.5\,GB & 28.96 \\
 & Monarch $4\times$ & 496M & 9.5\,GB & 25.26 \\
 & Bicameral $4\times$ & 496M & 9.5\,GB & \textbf{22.66} \\
\bottomrule
\end{tabular}
\end{table}

\paragraph{Low-precision, optimizer-state, and structured baselines.}
\Cref{tab:baselines} compares Bicameral against low-precision training (FP8, MXFP4), optimizer-state compression (GaLore, \citealp{zhao2024galore}; APOLLO, \citealp{zhu2025apollo}), low-rank factorizations, and end-to-end Monarch matrices~\citep{dao2022monarch} at the 20-layer, width-3072 shape over 1B tokens (\cref{app:hparams}).
FP8 and MXFP4 training nearly match BF16 STD 2B (24.02 and 24.27 vs.\ 24.00), but do not shrink master weights, gradients, or optimizer states.
GaLore (rank $d/2$, 27.3\,GB state) reaches 24.12 and APOLLO (rank 256, 19.3\,GB state) reaches 36.86 over this 3{,}392-update budget (\cref{app:hparams}); both keep full parameter counts, gradients, and inference weights, making them orthogonal to Bicameral (\cref{tab:method-compress}).
At exact matched stored counts and training states (17.4\,GB and 9.5\,GB), Bicameral outperforms both low-rank (26.11, 28.96) and end-to-end Monarch (25.54, 25.26), reaching 22.34 ($2\times$; 23.15 with $1\times$ embedding/norm LR) and 22.66 ($4\times$).

\subsection{Memory, throughput, and distributed training}
\label{sec:exp:memory}

\begin{figure}[t]
\centering
\includegraphics[width=\linewidth]{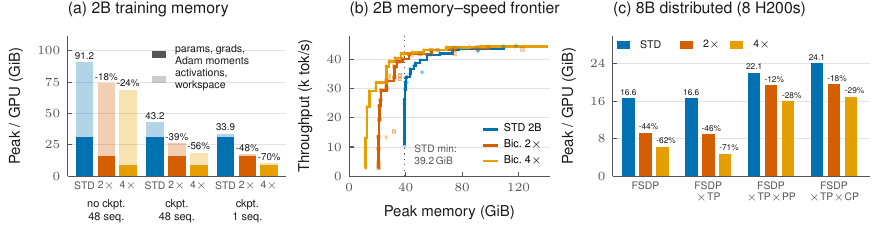}
\caption{Training memory and throughput. (a) Peak training memory per H200 at the 2B shape without and with per-block checkpointing (ckpt.). (b) Single-H200 training memory--throughput frontier (2B shape, global batch $576\times512$, micro-batches 1--96); lines trace maximum throughput within each memory budget. (c) Peak allocated memory per GPU at 8B scale on 8 H200s in TorchTitan (micro-batch 1; FSDP(8), FSDP(4)$\times$TP(2), FSDP(2)$\times$TP(2)$\times$PP(2), and FSDP(2)$\times$TP(2)$\times$CP(2) at sequence length 8{,}192).}
\label{fig:train-systems}
\end{figure}

\begin{figure}[t]
\centering
\includegraphics[width=\linewidth]{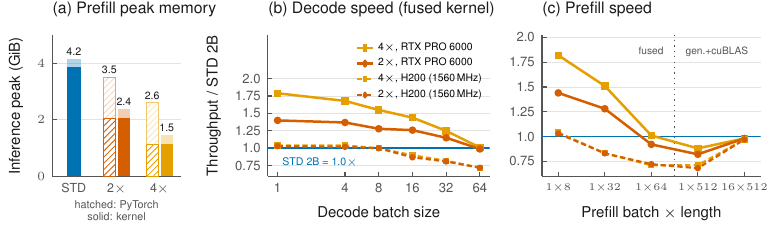}
\caption{Inference memory and throughput at the 2B shape. (a) Peak memory of an $8\times512$ prefill on one H200 with PyTorch generation (hatched) versus our kernels (solid); darker segments show resident weights. (b) Decoding throughput relative to STD 2B across batches 1--64 using our fused inference kernel on an RTX PRO 6000 Blackwell (1.8\,TB/s) and an H200 (4.8\,TB/s, fixed at 1560\,MHz). (c) Prefill throughput relative to STD 2B on both GPUs (same legend as panel b); prompts up to 64 tokens use the fused kernel and longer prompts materialize $\mathbf{W}$ once per pass for cuBLAS.}
\label{fig:infer-systems}
\end{figure}

\paragraph{Single-node training and MFU.}
Two materialization schedules keep generation cheap during training: \emph{per-update amortization} generates each $\mathbf{W}$ once per optimizer update and reuses it across gradient-accumulation micro-batches, while \emph{per-call rematerialization} regenerates each block's weights inside its activation checkpoint so at most one block's weights are resident.
In our 10B- and 40B-token runs without checkpointing, Bicameral matches STD 2B in both throughput and utilization (52.9--54.1\% MFU vs.\ 53.5--54.3\% for STD 2B; \cref{tab:mfu}).
Across single-H200 training configurations (\cref{fig:train-systems}a,b; \cref{tab:train-tradeoff}), Bicameral saves 18--38\% memory at STD speed without checkpointing, lowers the minimum training memory from 39.2\,GiB to 20.8\,GiB ($2\times$) and 11.5\,GiB ($4\times$), and under checkpointing reduces peak memory by 30--56\% at 0.92--0.97$\times$ throughput (micro-batches 48--96) and by up to 48\% ($2\times$) and 70\% ($4\times$) at micro-batch 1.

\paragraph{Distributed training.}
In TorchTitan~\citep{liang2025torchtitan} on 8 H200s at both 2B and 8B shapes (\cref{fig:train-systems}c; full 2B/8B results in \cref{app:distributed}), Bicameral maps cleanly onto 3D/4D parallelism: FSDP all-gathers compact codes and generates weights locally (halving FSDP communication at $2\times$); TP shards each code grid $\mathbf{Z}\in\mathbb{R}^{R\times C\times Q}$ along rows or columns across all 16 global tiles with no code replication or extra TP communication; PP stages own their codes and generators; and CP is unchanged.
Peak GPU memory drops in every configuration, by up to 46\% ($2\times$) and 71\% ($4\times$) at 8B, while throughput stays within 1--3\% of STD under per-step generation (PP) and 0.83--0.95$\times$ under per-micro-batch regeneration.

\paragraph{Inference kernels.}
Evaluating each generator as a fitted polynomial in tensor cores eliminates PyTorch's 256-wide intermediate buffer (\cref{fig:infer-systems}a) and cuts resident weight memory from 3.88\,GiB to 2.07 and 1.16\,GiB (saving 31--70\% total memory across batches 1--64 including KV cache).
For decoding and prompts up to 64 tokens, our fused inference kernel keeps generated weights in registers and multiplies them on the fly; longer prompts materialize $\mathbf{W}$ once per pass for cuBLAS (\cref{app:kernels}).
As shown in \cref{fig:infer-systems}b,c (\cref{tab:infer-profile}), memory-bandwidth-bound settings benefit most: on the RTX PRO 6000 Blackwell, Bicameral decodes up to 1.40$\times$ ($2\times$) and 1.79$\times$ ($4\times$) faster than STD 2B and remains at or above STD through batch 64, while accelerating short prefills and staying within 2\% of STD 2B on $16\times512$ prefill.
On the 1560\,MHz H200, Bicameral matches or exceeds STD 2B through batch 8 and stays within 3\% on $16\times512$ prefill (higher boost clocks further favor Bicameral; \cref{app:kernels}).

\section{Ablations}
\label{sec:ablations}

We ablate three design choices of Bicameral: the weight decay applied to the latent codes (\cref{sec:ablation:decay}), the arrangement and granularity of materialized tiles, and the nonlinearity of the weight generator (\cref{sec:ablation:tiling}).
All ablations use width-2048 models with 16 or 4 layers at $4\times$ compression (1.04B effective parameters at 16 layers), trained on 1B or 6B tokens, and each comparison changes only the ablated choice (\cref{app:hparams}).

\subsection{Weight decay for scale-free codes}
\label{sec:ablation:decay}

\begin{figure}[t]
\centering
\includegraphics[width=0.91\linewidth]{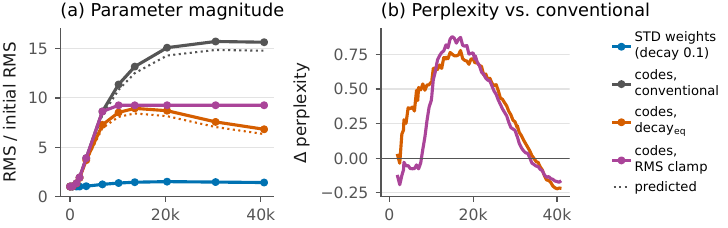}
\caption{(a) Parameter RMS relative to initialization over 6B tokens (16-layer $4\times$ codes under conventional decay, decay$_{\mathrm{eq}}$, and RMS clamp at $r^\star$; dotted: \cref{eq:walk}). (b) Perplexity relative to conventional decay.}
\label{fig:decay}
\end{figure}

\paragraph{AdamW induces weight magnitude growth in Bicameral.}
Because Bicameral weights are generated indirectly from codes and generators, conventional weight decay does not regularize them as expected. Scaling a matrix's codes by $c$ and its $\mathbf{G}_1$ by $1/c$ leaves $\mathbf{W}$ unchanged, and the value, output, up and down projections feed the residual stream, whose scale the next RMSNorm removes, leaving Bicameral's latent code norm unconstrained.
Additionally, the AdamW optimizer's weight update has a roughly fixed magnitude distribution, and is nearly orthogonal to the parameter, so the norm grows as a random walk~\citep{vanlaarhoven2017l2,hoffer2018norm,li2020exponential,kosson2024rotational}:
\begin{equation}
  r_t^2 \;\approx\; r_0^2 + K\sum_{s\le t}\eta_{\mathrm{code},s}^2,
  \label{eq:walk}
\end{equation}
where $r_t$ is the code RMS, $\eta_{\mathrm{code},s}=\alpha\eta_s$ is the code learning rate ($\alpha=10$ times the base rate $\eta_s$), and $K\approx u^2(1+\beta_1)/(1-\beta_1)$ with $u\approx0.2$ the RMS of Adam's normalized update per coordinate.
With the measured $K=0.81$, \cref{eq:walk} predicts the code RMS of our runs within 7\% (\cref{fig:decay}a).
The relative step $u\eta_{\mathrm{code},t}/r_t$ then does not depend on $\alpha$ (in a 4-layer Bicameral model, multipliers of 5, 10 and 20 end at the same $3.6$--$3.7\times10^{-4}$) and decays like $1/\sqrt{t}$ even at constant learning rate: the codes anneal themselves regardless of the schedule. Over 6B tokens their RMS grows $16\times$, while the weights of the standard model grow only $1.5\times$ under its weight decay (\cref{fig:decay}a).

\paragraph{Decay matched to the code learning rate.}
Decoupled decay $\mathbf{z}\leftarrow(1-\eta_{\mathrm{code},t}\lambda_{\mathrm{eff}})\mathbf{z}$ bounds this growth: balancing $K\eta_{\mathrm{code}}^2$ against $2\eta_{\mathrm{code}}\lambda_{\mathrm{eff}} r^2$ gives an equilibrium RMS $r^{\star}=\sqrt{K\eta_{\mathrm{code}}/(2\lambda_{\mathrm{eff}})}$, reached on a time scale $\tau = 1/(2\eta_{\mathrm{code}}\lambda_{\mathrm{eff}})$.
The usual convention scales decay down to $\lambda_{\mathrm{eff}}=\lambda/\alpha$ to keep the per-step decay $\eta_t\lambda$ fixed; for scale-free codes with $\alpha=10$ and $\lambda=1/30$, this leaves $\tau=50{,}000$ updates at peak learning rate, longer than our runs, and an unreachable equilibrium of 0.60.
We instead apply $\lambda=1/30$ at the codes' own rate ($\lambda_{\mathrm{eff}}=\lambda$, i.e.\ $\mathbf{z}\leftarrow(1-\alpha\eta_t\lambda)\mathbf{z}$, denoted decay$_{\mathrm{eq}}$), which shortens $\tau$ to 5{,}000 updates and gives $r^{\star}=\sqrt{K\alpha\eta/(2\lambda)}=0.19$.
At equilibrium the relative step is $u\alpha\eta_t/r^{\star}\propto\sqrt{\eta_t}$ and again follows the schedule.

\paragraph{Results.}
Equilibrium decay (decay$_{\mathrm{eq}}$) improves validation perplexity in all six paired comparisons (\cref{tab:decay}; four of them appear in \cref{fig:tiling}c), by 0.16--0.24, including from 18.60 to 18.42 at 6B tokens.
An RMS clamp at $r^\star$ gives a similar gain at 6B tokens (18.44), indicating that bounding the code norm drives the improvement.
The loss improvement arrives late (\cref{fig:decay}b): decay$_{\mathrm{eq}}$ trails while the learning rate is high, because its codes take relatively larger steps, and overtakes in the last 16\% of training as those steps anneal.

\subsection{Tiling pattern and tile count}
\label{sec:ablation:tiling}

\begin{figure}[t]
\centering
\includegraphics[width=0.89\linewidth]{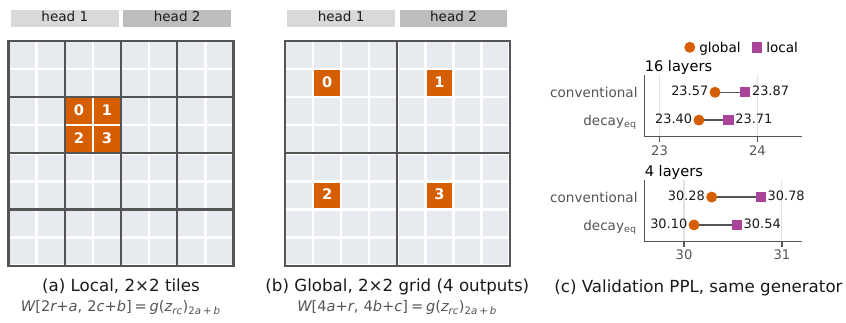}
\caption{(a,~b) Placement of values from one latent code in an $8\times8$ matrix: local tiling fills one tile, while global tiling sets one entry in each large tile ($4\times4$ grid in Bicameral). (c) Global vs.\ local validation perplexity under both decays ($4\times$, width 2048, 1B tokens).}
\label{fig:tiling}
\end{figure}

\begin{figure}[t]
\centering
\includegraphics[width=0.89\linewidth]{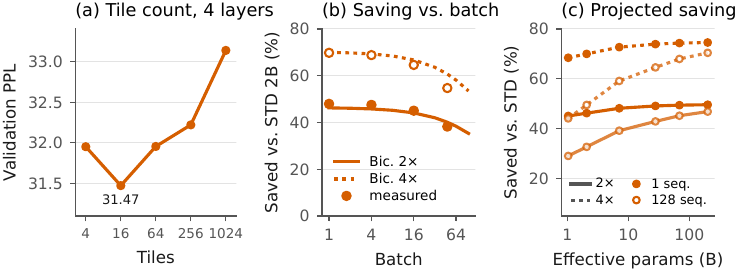}
\caption{(a) Perplexity vs.\ tile count (4 layers, $4\times$, 1B tokens; \cref{tab:tilecount}). (b) Checkpointed training memory saved vs.\ STD 2B: analytic (lines) and profiler (points). (c) Analytic checkpointed memory saving at micro-batches of 1 and 128 sequences of 512 tokens.}
\label{fig:limits}
\end{figure}

\paragraph{Global versus local tiling.}
A local tile fills a contiguous $t\times t$ block, whereas a global tile places one entry in each of $t^2$ large tiles (\cref{fig:tiling}a,b).
The two layouts differ on attention-internal channels, where the local-to-global permutation alters head grouping (\cref{app:tiling}).
Global tiling outperforms local tiling at width 2048 by 0.30--0.50 perplexity (\cref{fig:tiling}c) and is used for our 2B models, whereas local tiling performs better at width 768 with 64-channel heads (\cref{app:tiling}).

\paragraph{Tile count.}
In global tiling the number of large tiles equals the generator's output width regardless of matrix shape; in local tiling the output width equals tile area ($16\times16$ tiles at $4\times$ require 256 outputs).
At fixed $4\times$ compression, 16 global tiles achieves the lowest perplexity (\cref{fig:limits}a), and local $16\times16$ tiles trail 256 global tiles produced by the same generator (\cref{app:tiling}).

\paragraph{Generator nonlinearity.}
With a linear generator, global tiling reduces to a sum of $Q$ Kronecker products (\cref{app:tiling}).
Trained from scratch with the global-16 layout (width 2048, $4\times$, 1B tokens), Swish and linear generators perform comparably at 4 layers (30.28 vs.\ 30.23), while Swish achieves 1.2\% lower perplexity at 16 layers (23.57 vs.\ 23.86), showing increasing gains with depth.
Post-hoc probing of the trained 2B models (\cref{tab:nonlinearity}) confirms active use of nonlinearity primarily in attention. Replacing trained generators with least-squares affine fits raises perplexity from 14.56 to 143.5 (10B, $2\times$) and from 12.49 to 112.4 (40B, $2\times$), driven by attention (127.1 and 126.4) over FFN (16.86 and 20.92), whereas quadratic fits stay within 0.4\%, validating our inference kernels' polynomial basis (\cref{app:kernels}).

\section{Limitations}
\label{sec:limitations}

\paragraph{Computation.}
Bicameral executes the full dense FLOPs of its effective-size model plus a fixed per-materialization generation cost of $H(1+1/\rho)$ multiply-adds per weight.
At the 2B shape, this equals the compute of 395 ($2\times$) and 316 ($4\times$) training tokens per GPU per update (0.13--0.27\% without checkpointing; 0.8--7.7\% under per-block checkpointing across micro-batches 96--12), and 44 ($2\times$) and 15 ($4\times$) forward tokens per inference pass with our polynomial kernels (355 / 296 in PyTorch, $\approx$2\,ms on H200; \cref{app:kernels}).
While this cost amortizes cleanly across training, large batched prefills ($16\times512$: 0.97--0.98$\times$), and bandwidth-bound decoding, medium single-sequence prefills ($1\times512$: 0.68--0.71$\times$ on H200, 0.82--0.88$\times$ on RTX PRO 6000) and large-batch H200 decoding (0.72$\times$ at batch 64 at 1560\,MHz) remain slower than stored weights.

\paragraph{Activation memory.}
Bicameral does not shrink activations, so relative memory savings decrease with batch size (\cref{fig:limits}b): under checkpointing, from 48\% / 70\% at micro-batch 1 to 39\% / 56\% at 48, and 18--38\% without checkpointing across micro-batches 8--48 (\cref{tab:train-tradeoff}).

\paragraph{Training horizon and scale.}
We validate pre-training quality up to 40B tokens ($\approx$20 tokens per effective parameter) at 2B effective parameters, and distributed systems scaling up to 8B.
Analytic projections indicate training-memory savings approaching 50\% and 75\% at larger scales (47\% and 70\% at 200B; \cref{fig:limits}c); evaluating higher token-to-parameter ratios and model quality beyond 2B parameters is left to future work.

\section{Conclusion}
\label{sec:conclusion}

We introduce Latent Tensor Rematerialization, which generates weight matrices on demand as recomputable activations from compact latent codes.
We validate LTR with Bicameral, which matches a 2B dense baseline in perplexity and zero-shot accuracy at both 10B and 40B tokens with half the stored parameters, outperforms matched-storage dense, low-rank, and structured baselines, composes multiplicatively with quantization, cuts single-GPU and distributed FSDP/3D/4D training memory, and speeds up bandwidth-bound inference with fused kernels.

\newpage
\section*{Reproducibility statement}
\Cref{sec:method:bicameral} and \cref{app:hparams} specify the architecture, initialization, optimizer groups and schedules of all runs, and \cref{app:noise} the evaluation protocol and noise levels.
We will release the model checkpoints and their training code as well as the fused generator kernels.

\section*{AI use statement}

In this work, we used generative AI tools to implement methods: the model, training and evaluation code, and the fused generator kernels.
We used them to design experiments and give feedback on them: agents proposed ablations, controls and configurations, and launched and monitored the training jobs.
We used them to propose and refine hypotheses and to interpret results.
We used them to develop theoretical models and formulate mathematical claims: the random-walk model of code growth and the weight decay derived from it (\cref{sec:ablation:decay}), and the relabeling equivalence between global and local tiling (\cref{app:tiling}). We used them to prepare and verify the training and held-out data splits (\cref{app:hparams}).

We did not use generative AI tools to generate synthetic data sets, as this work uses none; translation and qualitative or thematic data analysis are not applicable to this work.

Additionally, we used generative AI tools to write and edit software, to create figures from our results logs, and to organize and summarize related literature and format the references. Agents wrote drafts of the paper from the authors' outline of claims and framing; the authors chose one draft and revised it over several rounds, giving detailed feedback and editing parts directly.

The authors posed the research questions, requested or approved experiments, and decided which results to report and their interpretations; several interpretations proposed by the tools were rejected in this review.
Every number in the paper was recomputed from raw experiment outputs (evaluation files and training logs) rather than copied from agent-written summaries, and results produced by agents were audited using their code, configurations and raw outputs.
The kernels were validated against reference implementations and gradient checks, and the equivalence between the tiling layouts was verified numerically in FP64.
We have reviewed all AI-assisted work, and we take responsibility for the final content of this work, including text, claims or artifacts produced with the aid of generative AI.

\newpage
\bibliography{references}
\newpage
\appendix
\section{Training details}
\label{app:hparams}

\begin{table}[H]
\centering
\caption{Hyperparameters of the 10B-token and 40B-token runs; $\eta$ is the base learning rate.}
\label{tab:hparams}
\small
\begin{tabular}{p{0.31\linewidth}p{0.61\linewidth}}
\toprule
Shared (10B runs) & $\eta$: peak $3\times10^{-4}$, 3{,}391 warmup updates (10\%), cosine to $3\times10^{-5}$ (10\%) at update 33{,}909. AdamW, $(\beta_1,\beta_2)=(0.9,0.95)$, $\epsilon=10^{-8}$, global clipping at 1.0. 576 sequences of 512 tokens per update (2 GPUs $\times$ 6 micro-batches of 48). FP32 parameters, gradients and moments; BF16 matrix multiplications. \\
\midrule
STD projections & $\eta$, decoupled decay 0.1; init $\mathcal{N}(0,1/d_{\mathrm{in}})$. \\
STD embedding, norm gains & $\eta$, no decay; embedding init $\mathcal{N}(0,0.02^2)$. \\
\midrule
Bicameral codes $\mathbf{Z}$ & $10\eta$, $\epsilon=10^{-9}$, $\mathbf{z}\leftarrow(1-10\eta_t/30)\,\mathbf{z}$ per step (decay$_{\mathrm{eq}}$); init $\mathcal{N}(0,0.0205^2)$. \\
Generators $\mathbf{G}_1,\mathbf{G}_2$ & $2\eta$, decoupled decay $1/30$; init $\mathcal{N}(0,1/Q)$ and $\mathcal{N}(0,1/256)$. \\
$\beta$, embedding, norm gains & $2\eta$, no decay; $\beta=1$ at init; embedding as STD. \\
\midrule
40B runs (STD 2B, STD 1B) & 2{,}304 sequences per update (4 GPUs $\times$ 12 micro-batches of 48, 33{,}909 updates, 3{,}391 warmup); optimizer, schedule, and initializations as above. \\
40B run (Bicameral $2\times$) & 2{,}304 sequences per update (micro-batch 48, 33{,}909 updates, 3{,}391 warmup); peak base $\eta=6\times10^{-4}$, cosine to $6\times10^{-6}$ (1\%); codes $\mathbf{z}\leftarrow(1-\eta_t)\,\mathbf{z}$ per step ($\lambda=0.1$ at $10\eta_t$); all other multipliers, generator decay ($1/30$ at $2\eta_t$), and initializations as above. \\
\bottomrule
\end{tabular}
\end{table}

At 10B tokens, code decay combines AdamW's decoupled decay $\lambda/\alpha=1/300$ with a pre-step scaling $1-\alpha\eta_t(\lambda-\lambda/\alpha)$, matching decoupled decay $\lambda=1/30$ at $10\eta_t$; at 40B tokens, $\lambda=0.1$ is applied directly in AdamW at $10\eta_t$.
Bicameral's initialization gives every materialized matrix an initial RMS of about 0.009 (vs.\ $1/\sqrt{d_{\mathrm{in}}}=0.018$ for STD 2B).

\paragraph{Baseline settings and hyperparameter controls.}
STD settings follow LLaMA, Llama 2, and Pythia~\citep{touvron2023llama,touvron2023llama2,biderman2023pythia}.
Consistent with prior structured-matrix architectures~\citep{qiu2024compute}, Bicameral's component learning rates, code decay, and initialization were selected on small proxy models and transferred directly to the 2B scale.
\Cref{tab:hparam-controls} reports hyperparameter controls across embedding/norm multipliers, learning rates, and initialization scales.

\begin{table}[H]
\centering
\caption{Hyperparameter controls for STD, low-rank, and Bicameral models.}
\label{tab:hparam-controls}
\footnotesize
\begin{tabular}{p{0.29\linewidth}p{0.21\linewidth}p{0.41\linewidth}}
\toprule
Control & Setting & Result (validation PPL) \\
\midrule
Embedding/norm LR $1\times$ for Bicameral & 20L, 1B tokens & Bic.\ $2\times$ 23.15 vs.\ STD 2B 24.00, low-rank 26.11 \\
Embedding/norm LR $2\times\!\to\!8\times$ & 4L, widths 512 / 1024 & STD $-4.0\%$ / $-3.6\%$; Bic.\ $-4.6\%$ / $-3.7\%$ \\
STD 1B and 2B at $2\times$ LR (all params) & 10B tokens & STD 1B 15.29 (1$\times$: 15.91); STD 2B 14.09 (1$\times$: 14.52); Bic.\ $2\times$ 14.56 (4.8\% below STD 1B) \\
STD 1B with $4\times$ projection LR & 16L, 1B tokens & 41.08 (1$\times$: 23.25), unstable \\
Bicameral at STD fan-in init scale & 4L, width 2048, 1B & $+2.3\%$ higher perplexity \\
STD with Bicameral's smaller init & 4L, width 2048, 1B & $-5.9\%$, matching STD at $2\times$ LR ($-6.2\%$) \\
Low-rank factor LR $2\times$ vs.\ $10\times$ & 4L, width 256 & 63.2 vs.\ 63.6 ($<1\%$ difference) \\
\bottomrule
\end{tabular}
\end{table}

\paragraph{Ablation models.}
Ablation models (\cref{sec:ablations}) use 16 or 4 layers, $d_{\mathrm{model}}=2048$, 16 query and 4 key--value heads, and SwiGLU width 8192, trained on 1B tokens (13{,}566 updates of 144 sequences) or 6B tokens (40{,}691 updates of 288 sequences) with 10\% warmup. ``Non-code LR'' in \cref{tab:decay} denotes the multiplier on generators, embedding, and normalization gains.

\paragraph{Matched-budget baselines (\cref{tab:baselines}).}
All runs in \cref{tab:baselines} use the 20-layer, width-3072 shape over 3{,}392 updates of 576 sequences (1.0B tokens, 10\% warmup) with the optimizer and schedule of \cref{tab:hparams} (conventional code decay).
FP8 (E4M3, per-tensor FP32 scale) and MXFP4 (E2M1, power-of-two scale per 32 values) keep FP32 master weights with straight-through gradients.
Low-rank ranks are 769 ($\mathbf{W}_{q,o}$), 307 ($\mathbf{W}_{k,v}$), and 1{,}118 (FFN) at $2\times$, and half at $4\times$.
GaLore~\citep{zhao2024galore} (rank $d/2$, 27.3\,GB state) and APOLLO~\citep{zhu2025apollo} (rank 256, channel scaling, 19.3\,GB state) each report the best point of a learning-rate sweep.
Monarch~\citep{dao2022monarch} trains compressed end-to-end at Bicameral's exact stored counts (17.4\,GB and 9.5\,GB state) with Bicameral's $2\times$ embedding/norm LR, sweeping both dense and structure-aware learning-rate rules~\citep{qiu2024compute}.
\Cref{tab:method-compress} summarizes the components compressed by each method.

\begin{table}[H]
\centering
\caption{Memory and communication components reduced by optimizer-state compressors versus Bicameral.}
\label{tab:method-compress}
\footnotesize
\setlength{\tabcolsep}{3.2pt}
\begin{tabular}{lcccccc}
\toprule
Method & Params & Master & Grads & Moments & Infer.\ wts & DP comm. \\
\midrule
GaLore~\citep{zhao2024galore} & -- & -- & per-layer & \checkmark & -- & -- \\
APOLLO~\citep{zhu2025apollo} & -- & -- & -- & \checkmark & -- & -- \\
FRUGAL~\citep{zmushko2024frugal} & -- & -- & -- & \checkmark (part.) & -- & -- \\
\textbf{Bicameral} & \checkmark & \checkmark & \checkmark & \checkmark & \checkmark & \checkmark \\
\bottomrule
\end{tabular}
\end{table}

\paragraph{Data.}
We tokenize the 100B-token sample of FineWeb~\citep{fineweb} with the OpenLLaMA v1 tokenizer~\citep{openllama} (32{,}000 tokens, byte fallback), separate documents with an end-of-sequence token, and hold out 20M tokens for validation.

\section{Noise and evaluation precision}
\label{app:noise}

Seed-to-seed standard deviation of final validation perplexity is 0.07 (0.3\%) for 16-layer, width-2048 Bicameral models at 1B tokens, and 0.1--0.4 at width 768 (three seeds, perplexity near 40).
On the 39{,}072-sequence evaluation, sampling standard error is 0.03 for an absolute perplexity and 0.002 for a paired difference between two models evaluated on the same sequences.

\section{Materialization, kernels, and compute accounting}
\label{app:kernels}

\paragraph{Training kernels and compute accounting.}
Our fused training kernels evaluate each code's hidden layer, Swish, and output in registers and write the assembled BF16 matrix directly in global-16 order, with a matching backward kernel.
Per-update amortization generates each matrix once per update (3.7\,GiB BF16 weights plus an FP32 gradient accumulator at 2B) and produces factor gradients bitwise identical to per-micro-batch regeneration; per-block checkpointing regenerates weights inside each block checkpoint so at most one block's weights are resident.
Following the PaLM convention against 989\,TFLOP/s H200 BF16 peak, MFU counts materialized-model FLOPs and HFU adds weight generation.
At 2B, generation costs the compute equivalent of 395 ($2\times$) and 316 ($4\times$) training tokens per GPU per update (513 and 414 per checkpointed micro-batch), and 44 ($2\times$) and 15 ($4\times$) forward tokens per inference pass with our polynomial kernels (355 / 296 in PyTorch, $\approx$2\,ms on H200).
\Cref{tab:mfu,tab:train-tradeoff} report MFU/HFU and the single-H200 training trade-off plotted in \cref{fig:train-systems}b.

\begin{table}[H]
\centering
\caption{Training throughput, MFU (materialized model FLOPs only), HFU (including weight generation), and generator FLOP share for the 10B (147k tokens/GPU/update) and 40B (295k tokens/GPU/update) runs without checkpointing.}
\label{tab:mfu}
\footnotesize
\setlength{\tabcolsep}{4.5pt}
\begin{tabular}{llrrrr}
\toprule
Runs & Model & Tokens/s/GPU & MFU & HFU & Gen.\ FLOP share \\
\midrule
\multirow{3}{*}{10B, 2 H200s} & STD 2B & 41.2k & 53.5\% & 53.5\% & -- \\
 & Bicameral $2\times$ & 40.7k & 52.9\% & 53.1\% & 0.27\% \\
 & Bicameral $4\times$ & 40.9k & 53.2\% & 53.3\% & 0.21\% \\
\midrule
\multirow{2}{*}{40B, 4 H200s} & STD 2B & 41.8k & 54.3\% & 54.3\% & -- \\
 & Bicameral $2\times$ & 41.6k & 54.1\% & 54.2\% & 0.13\% \\
\bottomrule
\end{tabular}
\end{table}

\begin{table}[H]
\centering
\caption{Training memory savings, generation FLOP share, and throughput relative to STD 2B across micro-batches on H200 (20-layer 2B shape; Bicameral $2\times$ / $4\times$).}
\label{tab:train-tradeoff}
\footnotesize
\setlength{\tabcolsep}{5.0pt}
\begin{tabular}{lccc}
\toprule
Training configuration & Memory saved & Gen.\ FLOP share & Throughput / STD 2B \\
\midrule
No checkpointing, micro-batch 48 & 18\% / 24\% & 0.27\% / 0.21\% & 1.00 / 0.99 \\
No checkpointing, micro-batch 16 & 23\% / 33\% & 0.13\% / 0.11\% & 1.01 / 1.01 \\
No checkpointing, micro-batch 8 & 26\% / 38\% & 0.13\% / 0.11\% & 1.04 / 1.04 \\
Per-block checkpointing, micro-batch 96 & 30\% / 45\% & 1.0\% / 0.8\% & 0.97 / 0.97 \\
Per-block checkpointing, micro-batch 48 & 39\% / 56\% & 2.0\% / 1.7\% & 0.92 / 0.92 \\
Per-block checkpointing, micro-batch 12 & 46\% / 69\% & 7.7\% / 6.3\% & 0.75 / 0.73 \\
\bottomrule
\end{tabular}
\end{table}

\paragraph{Inference kernels and dual-GPU profiling.}
For inference, each 16-value generator output is evaluated in tensor cores as a per-matrix least-squares polynomial in its BF16 code---all degree-1 and degree-2 monomials (44 for $Q=8$, 14 for $Q=4$), plus quartic terms $(\mathbf{u}^{\top}\mathbf{z})^4$ on 20 ($Q=8$) and 40 ($Q=4$) of 140 matrices, with exact values for the $<5\times10^{-5}$ outlier positions.
Generated weights match exact FP32 generators to $2.9\times10^{-3}$ median relative error ($<0.01\%$ perplexity change), accelerating $1\times512$ prefill by 14--15$\times$, $8\times512$ prefill by 3.5$\times$, and decoding by 73--91$\times$ over compiled PyTorch generation (\cref{fig:infer-systems}a).
For decoding (batches 1--64) and prompts $\le 64$ tokens, our fused inference kernel keeps generated weights in registers per warp with cross-CTA row splits (\texttt{wgmma} above 8 tokens on Hopper; \texttt{mma.sync} otherwise), matching FP64 references at the BF16 floor ($1.6\text{--}1.7\times10^{-3}$ relative error) and agreeing on generated tokens with the generate-to-memory path (61{,}440 positions, McNemar $p=0.90$).
Prompts above 64 tokens materialize $\mathbf{W}$ once per pass in BF16 for cuBLAS.
\Cref{tab:infer-profile} reports throughput on an NVIDIA H200 (4.8\,TB/s, fixed 1560\,MHz SM clock) and an NVIDIA RTX PRO 6000 Blackwell (1.8\,TB/s, \texttt{mma.sync} fused kernels); because STD 2B decoding is bandwidth-bound whereas Bicameral uses SM compute, higher H200 SM boost clocks (up to 1980\,MHz) further increase Bicameral's relative decode speed.

\begin{table}[H]
\centering
\caption{Inference memory savings (including KV cache) and throughput relative to STD 2B on H200 (1560\,MHz SM clock) and RTX PRO 6000 Blackwell (RTX 6000; Bicameral $2\times$ / $4\times$). Decoding and prompts $\le 64$ tokens use our fused inference kernel; longer prompts materialize $\mathbf{W}$ once per pass for cuBLAS.}
\label{tab:infer-profile}
\footnotesize
\setlength{\tabcolsep}{3.5pt}
\begin{tabular}{lccc@{\hspace{12pt}}lcc}
\toprule
Decode batch & Mem.\ saved & H200 & RTX 6000 & Prefill & H200 & RTX 6000 \\
\midrule
1 & 46\% / 70\% & 1.03 / 1.04 & 1.40 / 1.79 & $1\times8$ tokens & 1.03 / 1.04 & 1.44 / 1.82 \\
4 & 45\% / 68\% & 1.02 / 1.04 & 1.37 / 1.68 & $1\times32$ tokens & 0.83 / 0.83 & 1.28 / 1.51 \\
8 & 44\% / 66\% & 1.00 / 1.00 & 1.28 / 1.55 & $1\times64$ tokens & 0.72 / 0.71 & 0.92 / 1.01 \\
16 & 42\% / 63\% & 0.87 / 0.90 & 1.26 / 1.44 & $1\times512$ tokens & 0.68 / 0.71 & 0.82 / 0.88 \\
32 & 38\% / 56\% & 0.81 / 0.82 & 1.15 / 1.25 & $16\times512$ tokens & 0.97 / 0.97 & 0.98 / 0.98 \\
64 & 31\% / 47\% & 0.72 / 0.72 & 0.99 / 1.01 & & & \\
\bottomrule
\end{tabular}
\end{table}

\paragraph{Memory measurements.}
The 48-sequence training peaks in \cref{fig:train-systems}a measure PyTorch peak allocated memory over a full update (FP32 state, BF16 autocast, compiled models; 1 H200 $\times$ 12 steps checkpointed, 2 H200s $\times$ 6 steps uncheckpointed).
The analytic model of \cref{fig:limits}b,c sums 16 bytes per stored parameter, checkpointed block inputs, one block's activations, and (for Bicameral) one block's generated weights and gradients, agreeing with measured 48-sequence savings within one percentage point (40\% vs.\ 39\% at $2\times$).
The 1-sequence bars (\cref{fig:train-systems}a, 33.9\,GiB STD peak vs.\ 39.2\,GiB compiled in \cref{fig:train-systems}b) and measured points (\cref{fig:limits}b) use an eager-PyTorch profiler agreeing with the training harness within one percentage point at 48 sequences (38\%/55\% vs.\ 39\%/56\%).

\section{Distributed training}
\label{app:distributed}

We benchmarked TorchTitan~\citep{liang2025torchtitan} on 8 H200 GPUs at the 2B shape and an 8B shape (32 layers, width 4096, 32/8 heads, SwiGLU 14{,}336).
Every configuration matches single-GPU or FSDP(8) references (relative error $<7\times10^{-5}$ on loss, $<6\times10^{-4}$ on gradient norm, and bitwise-identical TP weight shards), and FSDP all-gather/reduce-scatter traffic is halved at $2\times$ (e.g., 3.9/4.1 vs.\ 7.6/7.8\,GiB at 2B under FSDP(2)$\times$CP(2)).
\Cref{tab:distributed} reports full 2B and 8B measurements.

\begin{table}[H]
\centering
\caption{Distributed training on 8 H200s in TorchTitan at 2B and 8B shapes (sequence length 512 except CP at 8{,}192). Peak allocated memory is at micro-batch 1; relative throughput (Bicameral $2\times$ / $4\times$ vs.\ STD) is at the largest fitting micro-batch.}
\label{tab:distributed}
\footnotesize
\setlength{\tabcolsep}{3.0pt}
\begin{tabular}{lcccc}
\toprule
Configuration (8 H200s) & 2B Peak GiB/GPU & 2B Rel.\ Thr. & 8B Peak GiB/GPU & 8B Rel.\ Thr. \\
 & (STD / $2\times$ / $4\times$) & ($2\times$ / $4\times$) & (STD / $2\times$ / $4\times$) & ($2\times$ / $4\times$) \\
\midrule
FSDP(8) & 5.4 / \textbf{3.5} / \textbf{2.6} & 0.94 / 0.94 & 16.6 / \textbf{9.3} / \textbf{6.3} & 0.83 / 0.85 \\
FSDP(4)$\times$TP(2) & 4.9 / \textbf{2.8} / \textbf{1.9} & 0.94 / 0.94 & 16.6 / \textbf{8.9} / \textbf{4.9} & 0.90 / 0.92 \\
FSDP(2)$\times$TP(2)$\times$PP(2), per-step gen. & 7.0 / \textbf{6.4} / \textbf{5.5} & 0.97 / 0.97 & 22.1 / \textbf{19.4} / \textbf{16.0} & 0.97 / 0.99 \\
FSDP(2)$\times$TP(2)$\times$CP(2), seq 8{,}192 & 9.6 / \textbf{8.4} / \textbf{7.6} & 0.94 / 0.95 & 24.1 / \textbf{19.7} / \textbf{17.0} & 0.89 / 0.90 \\
\bottomrule
\end{tabular}
\end{table}

\section{Quantization and downstream results}
\label{app:quant}

\begin{table}[H]
\centering
\caption{All quantization conditions of the 10B-token models: bits and storage of projection weights (BF16 when unquantized), validation perplexity (640-sequence subset), and zero-shot accuracy (\%). ``Codes'' quantizes only Bicameral's codes; ``all'' also quantizes its generators.}
\label{tab:quant-all}
\small
\setlength{\tabcolsep}{3.3pt}
\begin{tabular}{llrrcccccccc}
\toprule
Model & Quantized & Bits & GiB & PPL & ARC-e & ARC-c & HS & PIQA & WG & LAMB. & Avg. \\
\midrule
STD 2B & -- & 16.0 & 3.69 & 14.66 & 48.9 & 25.1 & 50.2 & 72.4 & 54.1 & 49.6 & 50.0 \\
 & INT8 & 8.1 & 1.87 & 14.66 & 49.0 & 25.0 & 50.2 & 72.3 & 53.7 & 49.6 & 50.0 \\
 & INT4 & 4.1 & 0.95 & 14.88 & 48.7 & 26.4 & 49.6 & 72.0 & 53.4 & 48.2 & 49.7 \\
\midrule
STD 1B & -- & 16.0 & 1.81 & 16.03 & 45.5 & 25.9 & 45.2 & 69.8 & 51.9 & 46.0 & 47.4 \\
 & INT8 & 8.1 & 0.92 & 16.04 & 45.5 & 26.0 & 45.2 & 69.7 & 52.0 & 46.0 & 47.4 \\
 & INT4 & 4.1 & 0.47 & 16.44 & 45.2 & 25.1 & 44.9 & 69.9 & 52.7 & 45.5 & 47.2 \\
\midrule
Bicameral $2\times$ & -- & 8.0 & 1.85 & 14.70 & 50.3 & 26.1 & 50.9 & 71.8 & 53.7 & 50.2 & 50.5 \\
 & INT8 codes & 4.1 & 0.94 & 14.70 & 50.3 & 25.8 & 50.9 & 71.7 & 53.7 & 50.3 & 50.4 \\
 & INT4 codes & 2.1 & 0.48 & 14.88 & 49.4 & 26.5 & 50.6 & 71.3 & 54.9 & 49.3 & 50.3 \\
 & INT8 all & 4.1 & 0.94 & 14.71 & 50.3 & 26.1 & 50.9 & 71.7 & 53.9 & 50.2 & 50.5 \\
 & INT4 all & 2.1 & 0.48 & 16.04 & 47.9 & 26.5 & 49.8 & 70.7 & 53.8 & 47.3 & 49.3 \\
\midrule
Bicameral $4\times$ & -- & 4.0 & 0.92 & 15.85 & 46.5 & 26.6 & 46.4 & 70.5 & 49.7 & 46.5 & 47.7 \\
 & INT8 codes & 2.0 & 0.47 & 15.85 & 46.3 & 26.6 & 46.4 & 70.3 & 50.2 & 46.6 & 47.7 \\
 & INT4 codes & 1.0 & 0.24 & 16.17 & 46.3 & 27.0 & 46.5 & 70.9 & 49.4 & 44.6 & 47.5 \\
 & INT8 all & 2.0 & 0.47 & 15.85 & 46.5 & 26.7 & 46.4 & 70.3 & 49.7 & 46.4 & 47.7 \\
 & INT4 all & 1.0 & 0.24 & 17.95 & 44.1 & 26.0 & 44.8 & 68.8 & 50.9 & 42.2 & 46.1 \\
\bottomrule
\end{tabular}
\end{table}

\section{Code weight decay}
\label{app:decay}
\Cref{tab:decay} lists the six paired comparisons of \cref{sec:ablation:decay}; the four 1B-token rows with $2\times$ non-code LR also appear in \cref{fig:tiling}c.

\begin{table}[H]
\centering
\caption{Validation perplexity with conventional code decay and with decay$_{\mathrm{eq}}$.}
\label{tab:decay}
\small
\begin{tabular}{llccccc}
\toprule
Layers & Tiling & Non-code LR & Tokens & Conventional & decay$_{\mathrm{eq}}$ & $\Delta$ PPL \\
\midrule
16 & global & $1\times$ & 6B & 18.60 & \textbf{18.42} & $-0.18$ \\
16 & global & $1\times$ & 1B & 23.90 & \textbf{23.73} & $-0.17$ \\
16 & global & $2\times$ & 1B & 23.57 & \textbf{23.40} & $-0.16$ \\
16 & local & $2\times$ & 1B & 23.87 & \textbf{23.71} & $-0.17$ \\
4 & global & $2\times$ & 1B & 30.28 & \textbf{30.10} & $-0.18$ \\
4 & local & $2\times$ & 1B & 30.78 & \textbf{30.54} & $-0.24$ \\
\bottomrule
\end{tabular}
\end{table}

\section{Tiling and generator nonlinearity}
\label{app:tiling}

\paragraph{Kronecker form, relabeling equivalence, and generator nonlinearity.}
With a linear generator $g(\mathbf{z})=\mathbf{G}\mathbf{z}$, global tiling reduces to $\mathbf{W}=\sum_{q=1}^{Q}\mathbf{G}_{q}\otimes\mathbf{Z}_{q}$ (reshaped column $\mathbf{G}_q\in\mathbb{R}^{t\times t}$, code plane $\mathbf{Z}_q\in\mathbb{R}^{R\times C}$), while local tiling reverses the factors, $\mathbf{W}=\sum_q\mathbf{Z}_q\otimes\mathbf{G}_q$.
More generally, global and local tiling are related by fixed row and column permutations $\mathbf{W}_{\mathrm{loc}}=\mathbf{P}_{\mathrm{in}}\mathbf{W}_{\mathrm{glob}}\mathbf{P}_{\mathrm{out}}^{\top}$: relabeling the residual stream and FFN hidden channels (which commutes with RMSNorm and SwiGLU) transforms every projection except the attention-internal channels of $\mathbf{W}_{q,k,v,o}$, where the permutation alters head grouping and rotary pairs (verified numerically in FP64 to $7\times10^{-8}$ relative error).
\Cref{tab:nonlinearity} reports post-hoc least-squares affine ($[1,\mathbf{z}]$) and quadratic ($[1,\mathbf{z},\mathbf{z}_i\mathbf{z}_j]$) fits of the trained 2B generators over each matrix's codes without retraining.

\begin{table}[H]
\centering
\caption{Post-hoc least-squares linear and quadratic fits of trained 2B generators (39{,}072-sequence PPL, no retraining). ``Attn.'' and ``FFN'' linearize only $\mathbf{W}_{q,k,v,o}$ or $\mathbf{W}_{\mathrm{gate},\mathrm{up},\mathrm{down}}$.}
\label{tab:nonlinearity}
\footnotesize
\setlength{\tabcolsep}{3.8pt}
\begin{tabular}{lccccc}
\toprule
Endpoint & Exact & Linear (all) & Linear (attn.) & Linear (FFN) & Quadratic \\
\midrule
10B Bicameral $2\times$ & \textbf{14.56} & 143.5 & 127.1 & 16.86 & 14.62 \\
10B Bicameral $4\times$ & \textbf{15.72} & 81.2 & 81.6 & 16.22 & 15.74 \\
40B Bicameral $2\times$ & \textbf{12.49} & 112.4 & 126.4 & 20.92 & 12.51 \\
\bottomrule
\end{tabular}
\end{table}

\paragraph{Tile count and additional widths.}
\Cref{tab:tilecount} lists the values of \cref{fig:limits}a alongside a sweep with $\mathbf{G}_2$ rescaled at initialization to match the 16-tile weight RMS.
At 16 layers and width 2048 (1B tokens, code LR $4\times$), global-16 reaches 24.22 vs.\ 24.63 for global-64 and 25.47 for local $16\times16$; at width 1024 (matched RMS), global-4 reaches 29.82 / 29.18 vs.\ 29.91 / 29.54 for global-16 at code LR $4\times$ / $8\times$.
\Cref{tab:mig768} reports width-768 three-seed results.

\begin{table}[H]
\centering
\caption{Tile count at 4 layers, width 2048, $4\times$ compression, 1B tokens (code LR $4\times$, other parameters $1\times$): validation PPL with default and RMS-matched initialization. Parameters are per generator.}
\label{tab:tilecount}
\small
\begin{tabular}{llrcc}
\toprule
Layout & Generator & Parameters & Default init. & Matched init. \\
\midrule
Global, 4 tiles & $1\to256\to4$ & 1{,}281 & 31.95 & 32.32 \\
Global, 16 tiles & $4\to256\to16$ & 5{,}121 & \textbf{31.47} & (reference) \\
Global, 64 tiles & $16\to256\to64$ & 20{,}481 & 31.96 & 32.01 \\
Global, 256 tiles & $64\to256\to256$ & 81{,}921 & 32.22 & 32.08 \\
Global, 1024 tiles & $256\to256\to1024$ & 327{,}681 & 33.14 & -- \\
Local, $16\times16$ tiles & $64\to256\to256$ & 81{,}921 & 32.57 & -- \\
\bottomrule
\end{tabular}
\end{table}

\begin{table}[H]
\centering
\caption{Width 768, 12 layers, 500M tokens (33{,}909 updates), three seeds (2{,}048-sequence PPL).}
\label{tab:mig768}
\small
\begin{tabular}{lrcccc}
\toprule
Model & Stored & Seed 1337 & Seed 2027 & Seed 4099 & Mean \\
\midrule
STD & 74.3M & 38.03 & 37.71 & 37.76 & 37.83 \\
Bicameral $2\times$, global & 37.7M & 37.74 & 37.32 & 37.59 & 37.55 \\
Bicameral $2\times$, local & 37.7M & 37.48 & 37.20 & 37.55 & 37.41 \\
Bicameral $4\times$, global & 19.0M & 41.78 & 41.56 & 41.70 & 41.68 \\
Bicameral $4\times$, local & 19.0M & 41.13 & 40.61 & 41.30 & 41.01 \\
\bottomrule
\end{tabular}
\end{table}

\end{document}